\documentclass[conference]{IEEEtran}
\IEEEoverridecommandlockouts
\usepackage{cite}
\usepackage{url}
\usepackage{amsmath,amssymb,amsfonts}
\usepackage{algorithmic}
\usepackage{graphicx}
\usepackage{textcomp}
\usepackage{xcolor}
\usepackage{booktabs}
\def\BibTeX{{\rm B\kern-.05em{\sc i\kern-.025em b}\kern-.08em
    T\kern-.1667em\lower.7ex\hbox{E}\kern-.125emX}}

\begin{document}
 
\title{A Hybrid Vision Framework for Autonomous Driving in the FIRA Urban Challenge}

\author{
\IEEEauthorblockN{
Walter Iran Amador Valenzuela,
Bo Zhou,
MengCheng Lau*
}

\IEEEauthorblockA{
School of Engineering and Computer Science\\
Laurentian University\\
Sudbury, Ontario, Canada\\
wamador\_valenzuela@laurentian.ca,
bzhou1@laurentian.ca,
mclau@laurentian.ca
}
}

\maketitle

\begin{abstract}
Autonomous driving remains a challenging problem in mobile robotics due to the need for reliable perception, decision making, and control under limited computational resources. This paper presents a lightweight hybrid vision framework for autonomous driving in the FIRA Urban Challenge using the AGILEX LIMO platform. The proposed system combines classical computer vision techniques for lane and obstacle detection with a YOLOv8n-based traffic sign recognition module. A hierarchical finite state machine architecture coordinates line following, junction handling, traffic sign interpretation, and obstacle avoidance, while a proportional-derivative controller generates real-time steering commands. To evaluate the suitability of learning-based perception for embedded robotic platforms, a comparative study between AprilTag and YOLO-based traffic sign recognition was conducted. Experimental results demonstrate that although AprilTags provide superior geometric accuracy, the YOLO-based approach offers greater robustness under partial occlusion, varying illumination conditions, and non-ideal viewing angles. Operating entirely on onboard CPU resources using only the RGB stream from an RGB-D camera, the proposed framework achieved an average processing rate of 14.5 FPS while successfully performing autonomous navigation tasks in FIRA-style environments. The results demonstrate that combining lightweight deep learning with classical vision methods provides an effective solution for embedded autonomous driving applications.
\end{abstract}

\begin{IEEEkeywords}
Autonomous Driving, Computer Vision, YOLO, Mobile Robotics, FIRA Urban Challenge
\end{IEEEkeywords}

\section{Introduction}

Autonomous driving has emerged as one of the most active research areas in mobile robotics and intelligent transportation systems, with applications spanning robot taxis, autonomous delivery vehicles, warehouse logistics systems, mining equipment, and agricultural robots \cite{betz2023tum,grigorescu2020survey}. Recent developments by companies such as Waymo, Baidu Apollo, and Tesla have demonstrated the potential of intelligent vehicles to operate in complex urban environments through the integration of perception, decision making, and control systems. Despite these advances, achieving reliable autonomous navigation remains a challenging problem due to environmental uncertainty, dynamic obstacles, varying illumination conditions, and the need for real-time operation under limited computational resources.

Educational and competition platforms provide an important testbed for evaluating autonomous driving technologies at a smaller scale. Among these, the FIRA Autonomous Cars Challenge offers a structured environment in which robots must perform key autonomous driving tasks such as lane following, traffic sign interpretation, obstacle avoidance, and route planning \cite{fira_autonomous_cars,fira_rules2025}. These challenges closely resemble many of the perception and navigation problems encountered by full-scale autonomous vehicles while remaining accessible for academic research and student development. Recent team description papers have demonstrated a variety of perception, navigation, and control strategies for the FIRA challenge, highlighting the ongoing need for robust and computationally efficient autonomous driving solutions \cite{urubots2025}.

Traditional vision-based autonomous driving systems often rely on handcrafted image processing techniques because of their simplicity and computational efficiency. More recently, deep learning based methods, particularly YOLO object detectors, have demonstrated significant improvements in robustness and detection accuracy under challenging environmental conditions. However, deploying such approaches on embedded robotic platforms remains challenging due to the trade-off between perception performance and computational cost.

This paper presents a hybrid vision-based autonomous driving framework for the AGILEX LIMO platform that combines classical computer vision techniques with a YOLOv8n traffic sign detector. The proposed system performs lane following, traffic sign recognition, junction handling, and obstacle avoidance using only the RGB stream from an RGB-D camera and onboard CPU resources. The primary contributions of this paper are threefold. First, a lightweight perception framework combining HSV-based lane and obstacle detection with YOLOv8n traffic sign recognition is developed for embedded autonomous driving. Second, a comparative evaluation between AprilTag and YOLO-based traffic sign recognition is conducted under realistic FIRA competition conditions. Third, a hierarchical finite state machine architecture is proposed to integrate perception, decision making, and control into a unified autonomous driving framework capable of real-time operation on resource-constrained robotic platforms.

\section{Background}

Vision-based autonomous driving has been extensively studied in both academic research and robotic competitions. Cameras remain one of the most widely used sensing modalities because they provide rich environmental information at relatively low cost. Early autonomous navigation systems relied heavily on handcrafted computer vision techniques such as color segmentation, edge detection, Hough transforms, and region-of-interest analysis for lane following and obstacle detection \cite{hillel2014lane}. While computationally efficient, these approaches often struggle under challenging environmental conditions including illumination changes, shadows, reflections, and partial occlusions.

Recent advances in deep learning have significantly improved perception performance through the use of convolutional neural networks and object detection frameworks. Among these approaches, the YOLO family of detectors has become particularly popular because it provides a favorable balance between detection accuracy and computational efficiency \cite{redmon2016,terven2023yolo}. YOLO-based systems have been successfully applied to traffic sign recognition, obstacle detection, and scene understanding tasks in both full-scale autonomous vehicles and mobile robotic platforms \cite{chen2024tsr,flores2024yolo,wang2025tsr}. These detectors are capable of maintaining robust performance under varying lighting conditions, viewing angles, and partial occlusions, making them attractive for autonomous driving applications.

In parallel with deep learning approaches, fiducial marker systems such as ArUco and AprilTag have become widely adopted in robotics due to their reliable identification capabilities and accurate pose estimation \cite{apriltag2011,wang2016apriltag2,garrido2014aruco}. These systems are particularly attractive in controlled environments because they require little or no training data while providing deterministic identification and precise localization information. However, their performance may degrade when markers are partially occluded, viewed from extreme angles, or affected by environmental noise.

Consequently, a growing body of research has investigated the trade-offs between marker-based and learning-based perception systems for autonomous navigation. While AprilTags generally provide superior geometric accuracy and distance estimation, deep learning based approaches often demonstrate greater robustness under realistic operating conditions. The results obtained in this work are consistent with recent findings indicating that YOLO-based traffic sign recognition systems provide improved tolerance to environmental variability while maintaining sufficient real-time performance for embedded robotic applications \cite{flores2024yolo,wang2025tsr}.

\section{Methodology}

\begin{figure}[ht]
\centering
\includegraphics[width=1.0\columnwidth, trim=5.5cm 1cm 8.5cm 1cm,
    clip]{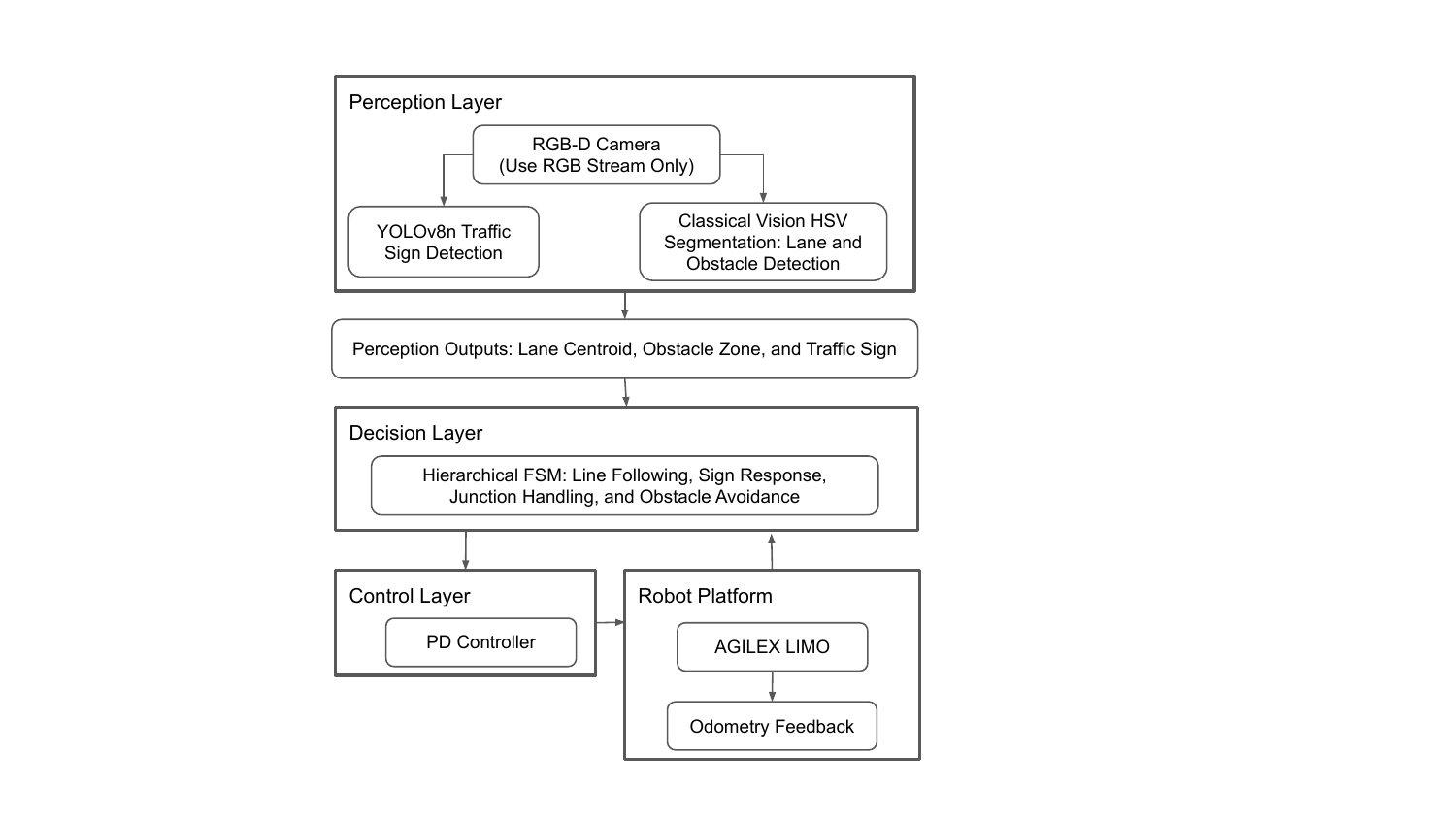}
\caption{Overall system architecture including perception, control, and navigation modules.}
\label{fig:architecture}
\end{figure}

The proposed system consists of four interconnected modules. The image processing module extracts lane and obstacle information using classical computer vision techniques, while the traffic sign detection module employs a YOLOv8n detector to recognize navigation signs. The resulting perception information is processed by a navigation finite state machine responsible for behavioral decision making. Finally, the motion control module converts navigation commands into steering and velocity actions executed by the robot platform. Images are acquired through an RGB-D camera and processed by both classical vision and deep learning pipelines. Navigation decisions are generated through a finite state machine and executed through a PD controller. The overall architecture of the proposed autonomous driving system is shown in Fig.~\ref{fig:architecture}.

\subsection{Classical Vision-Based Environment Perception}

Before introducing deep learning-based perception, a lightweight image processing framework was developed to provide reliable scene understanding using only RGB images. The primary objective of this subsystem was to identify navigable regions and potential hazards while maintaining computational efficiency suitable for embedded deployment.

\subsubsection{ROS2 Perception Pipeline}

The perception framework was implemented using ROS2 \cite{ros2} to facilitate modular development and communication between sensing, processing, and control components.

\begin{figure}[ht]
\centering
\includegraphics[width=1.0\columnwidth]{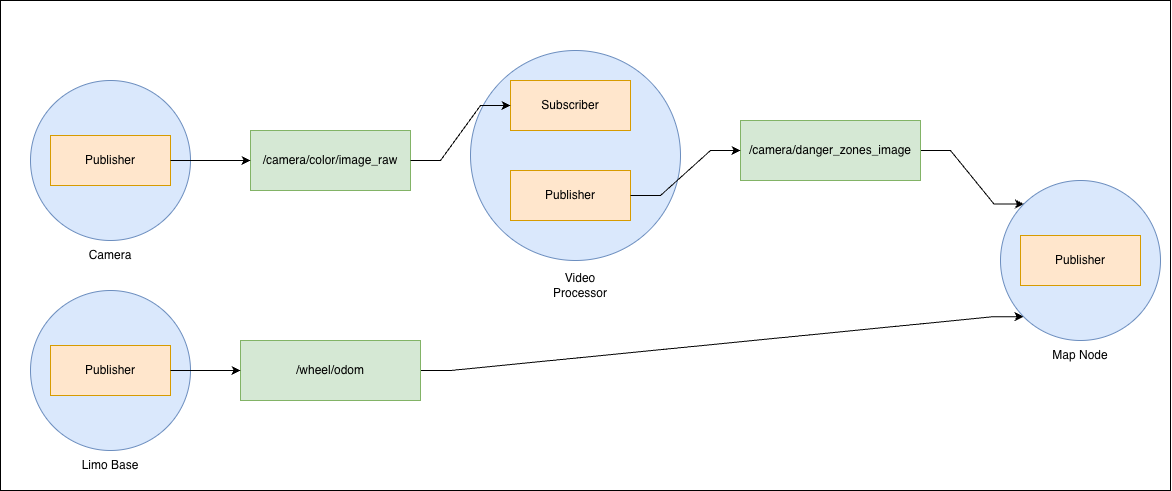}
\caption{ROS2 publisher-subscriber architecture used in the perception framework.}
\label{fig:ros_architecture}
\end{figure}

Figure~\ref{fig:ros_architecture} presents the overall ROS2 architecture.

The camera node continuously publishes RGB images to the processing module. The image processing node performs segmentation, danger-zone analysis, and obstacle detection before publishing the resulting navigation information. Additional odometry information is provided by the LIMO base controller and can be used for localization and debugging purposes.

The ROS2 implementation allows independent development and testing of each subsystem while supporting real-time communication among perception and control modules.

\subsubsection{HSV-Based Scene Segmentation}

The perception pipeline begins by acquiring images from the onboard RGB camera through the ROS2 camera interface. Each image is resized to a resolution of 640 × 480 pixels and converted from the BGR color space into the HSV color representation. The HSV representation was selected because it provides greater robustness against illumination changes and simplifies color-based object extraction.

Assuming the FIRA environment contains a colored navigation surface (e.g. green) that serves as the primary navigable area. Consequently, a green color mask is applied to isolate the floor region from the surrounding environment. However, the presence of shadows, reflections, and colored markings introduces significant noise into the segmented image.

\begin{figure}[ht]
\centering
\includegraphics[width=1.0\columnwidth]{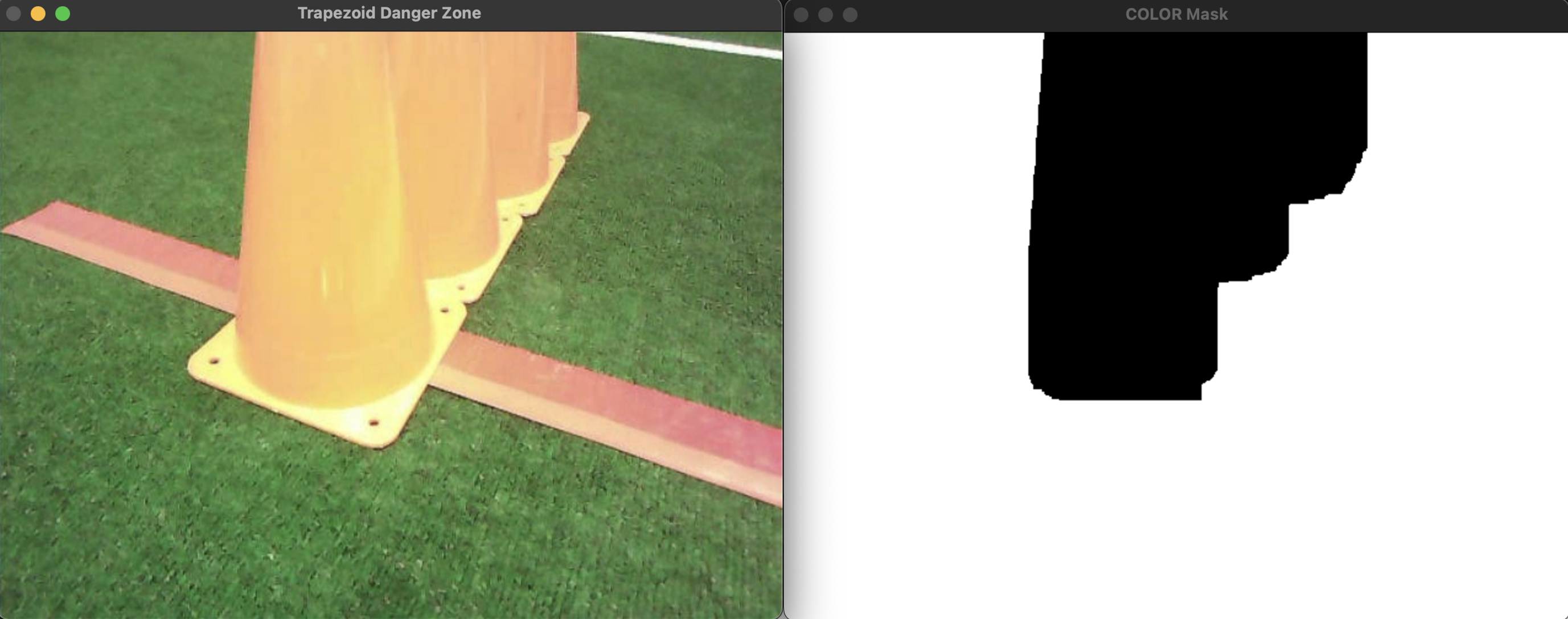}
\caption{HSV-based segmentation used to extract the navigable region.}
\label{fig:hsv_segmentation}
\end{figure}

To improve segmentation quality, a morphological closing operation is applied using a large 100 × 100 kernel. This operation removes small gaps and eliminates floor markings such as white, yellow, and red tapes that could otherwise be misclassified as obstacles. Fig.~\ref{fig:hsv_segmentation} presents an example of the resulting segmentation output.

The resulting binary image provides a simplified representation of the environment in which white pixels correspond to navigable areas and black pixels represent obstacles or prohibited regions.

\subsubsection{Trapezoidal Safety Region Representation}

To transform segmented image information into navigation decisions, a trapezoidal safety representation was developed. The trapezoid approximates the region immediately reachable by the robot and accounts for the perspective distortion introduced by the forward-facing camera.

\begin{figure}[ht]
\centering
\includegraphics[width=1.0\columnwidth]{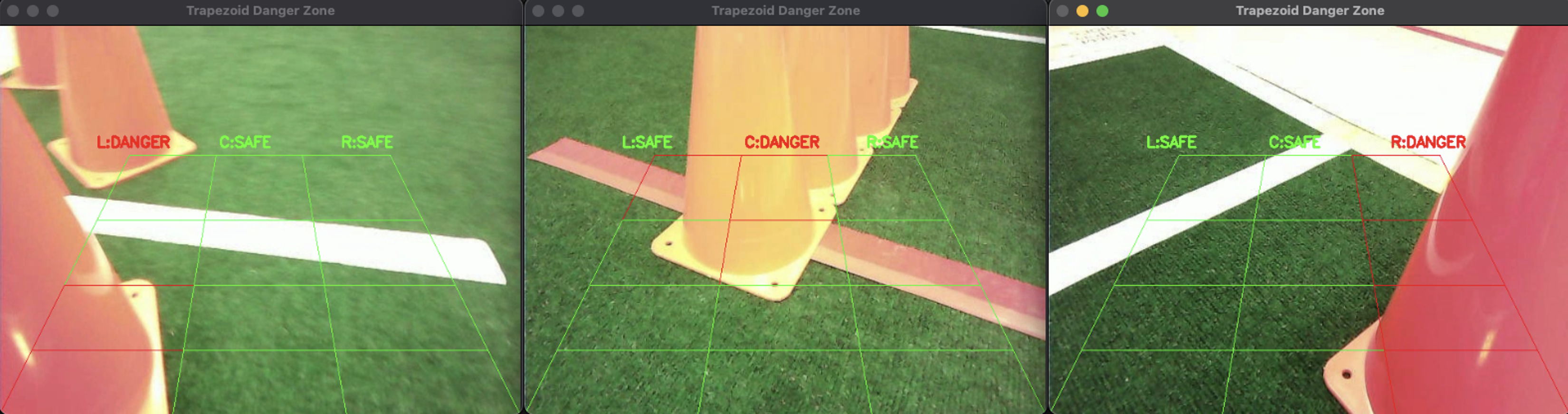}
\caption{Trapezoidal safety region used for navigation decision making.}
\label{fig:danger_regions}
\end{figure}

The safety region occupies the lower portion of the image and spans approximately 320 pixels along its upper boundary and 640 pixels along its lower boundary. This corresponds to a physical area of approximately 32 cm by 30 cm in front of the robot. Fig.~\ref{fig:danger_regions} illustrates the proposed safety region representation.

The trapezoid is divided into three primary regions corresponding to the left, center, and right portions of the robot's field of view. Each region is further subdivided into four smaller sectors to provide finer spatial analysis.

For each sector, the proportion of navigable pixels is computed. A sector is classified as dangerous when the percentage of navigable pixels falls below a predefined threshold of 70\%. To reduce false positives caused by noise and segmentation artifacts, navigation decisions are based on groups of adjacent sectors rather than individual sectors. This representation converts raw image information into a compact spatial model that can be efficiently evaluated by the navigation system.

\subsubsection{Design Considerations and Alternative Approaches}

Several alternative perception approaches were investigated during development. In particular, a semantic segmentation framework based on YOLO11n-seg was evaluated with the objective of simultaneously identifying navigable regions, known obstacles, and unknown objects.

Although semantic segmentation provided richer environmental information, experimental evaluation revealed two significant limitations. First, segmentation accuracy on the large green floor region was insufficient for reliable navigation. Second, the computational overhead substantially reduced system responsiveness.

Consequently, the classical HSV-based approach was selected for lane and obstacle segmentation due to its superior computational efficiency and reliability under the constraints of embedded operation.

We will discuss the experiments that highlight the practical trade-off between perception richness and real-time performance in mobile robotic systems in Section~\ref{sec:experiments}.

\subsection{Traffic Sign Recognition} \label{sec:sign}

Traffic sign recognition is a critical perception capability for autonomous vehicles because navigation decisions often depend on the correct interpretation of roadside signs \cite{chen2024tsr}. Recent studies have demonstrated that YOLO-based detectors provide an effective balance between detection accuracy and real-time performance \cite{flores2024yolo,wang2025tsr}. Unlike traditional fiducial marker systems, the proposed approach employs a deep learning-based detector that recognizes real traffic signs under varying environmental conditions.

\subsubsection{Traffic Sign Dataset}

A custom dataset was created to represent the traffic signs used in the FIRA Urban Challenge. The dataset contains six navigation-related traffic sign classes, namely Stop, Forward, Left, Right, No Entry, and Dead End. These signs correspond to the traffic instructions encountered during the FIRA Urban Challenge and are used by the navigation system to determine appropriate driving actions.

A total of 518 images were collected and manually annotated. The dataset was partitioned into 438 training images, 40 validation images, and 40 testing images. To improve generalization, several augmentation techniques were applied, including illumination variation and moderate geometric transformations.

\begin{figure}[ht]
\centering
\includegraphics[width=1.0\columnwidth]{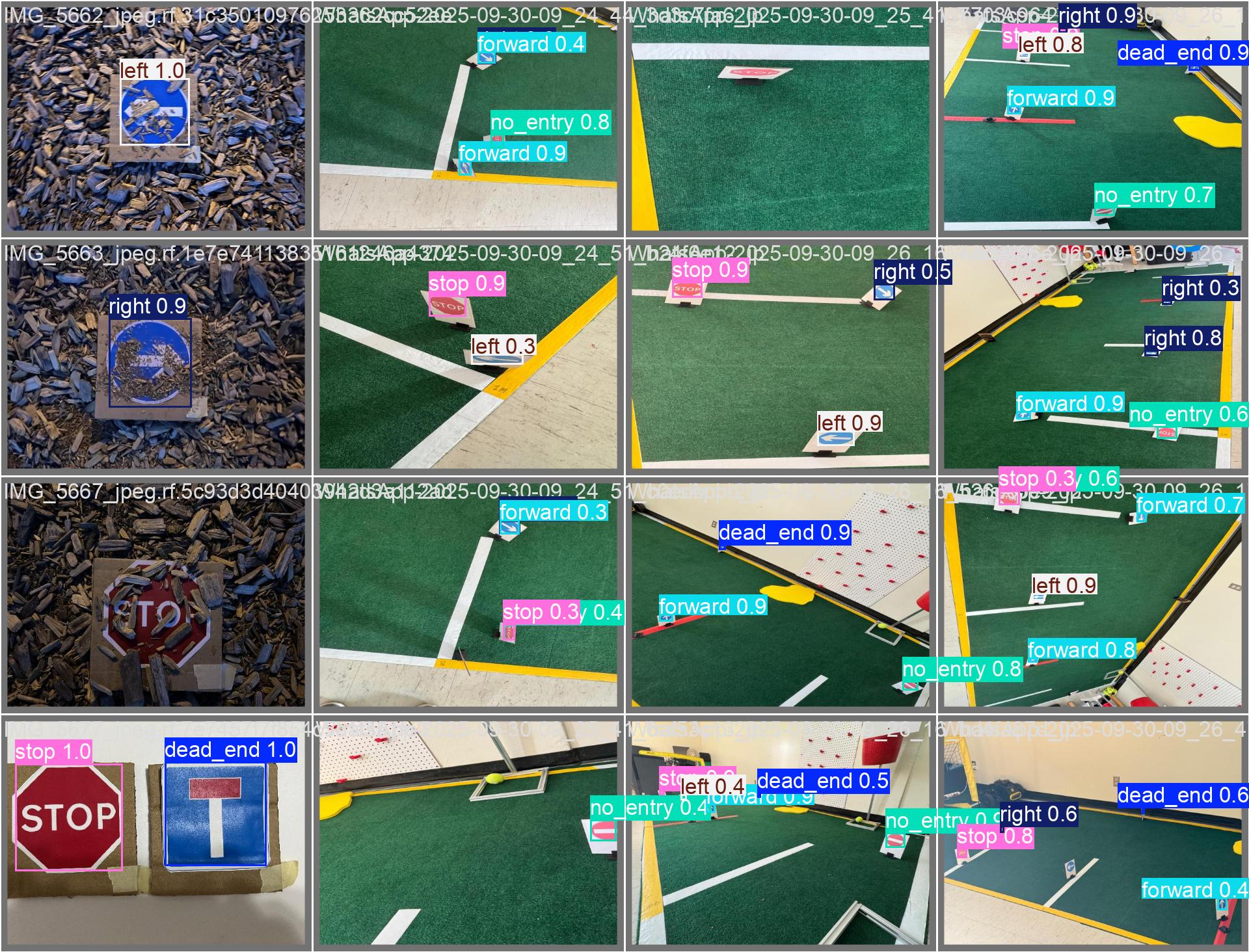}
\caption{Examples of annotated bounding boxes used for YOLOv8n training.}
\label{fig:dataset_sample}
\end{figure}

\begin{figure}[ht]
\centering
\includegraphics[width=1.0\columnwidth]{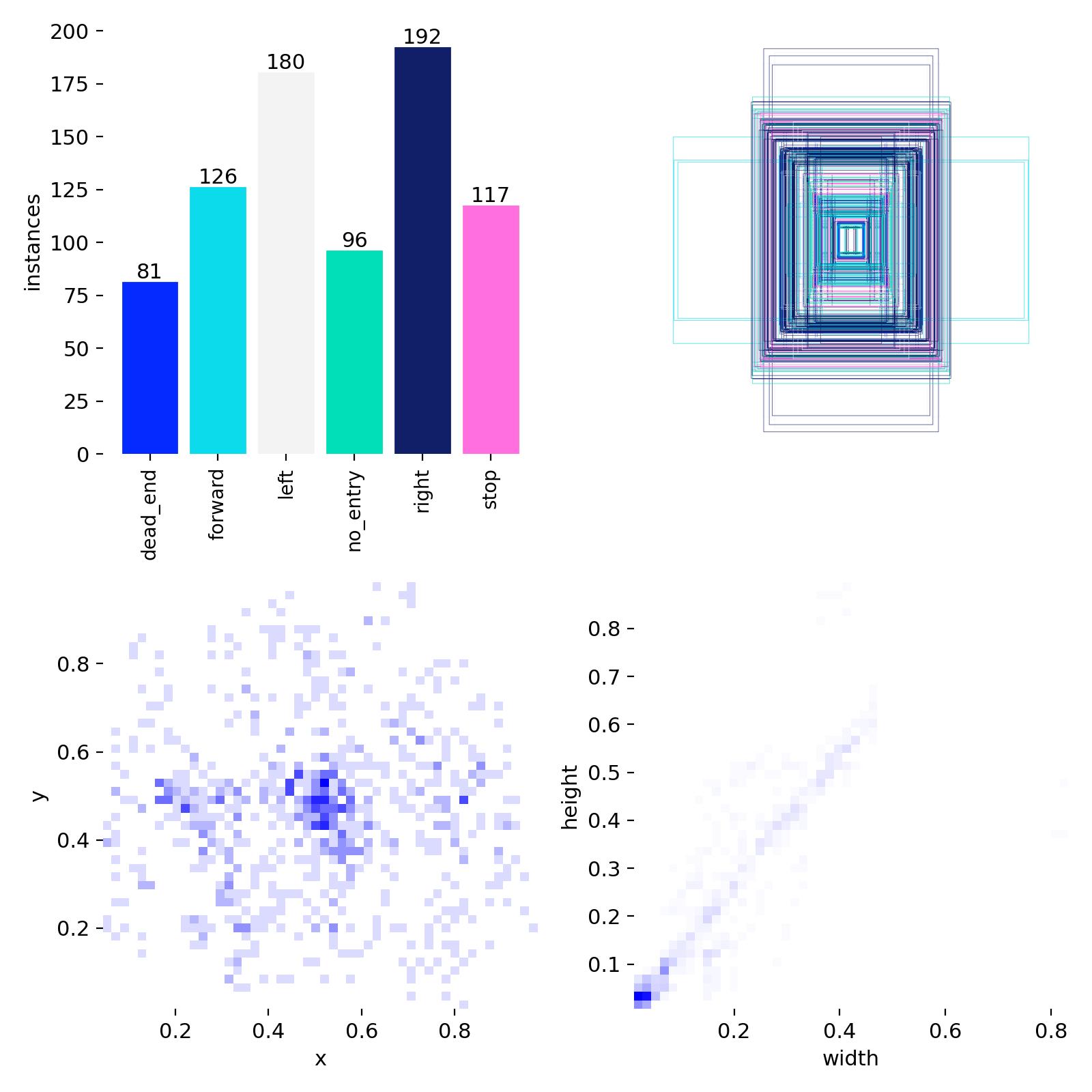}
\caption{Distribution of traffic sign classes and annotated bounding boxes used for YOLOv8n training.}
\label{fig:dataset_distribution}
\end{figure}

Fig.~\ref{fig:dataset_distribution} presents the distribution of classes and bounding boxes within the training dataset.

\subsubsection{YOLOv8n Detector}

Traffic sign recognition was implemented using a fine-tuned YOLOv8n detector. The YOLOv8n architecture was selected due to its favorable balance between detection accuracy and computational efficiency, making it suitable for deployment on embedded robotic platforms.

Training was performed using the Ultralytics framework \cite{yolov8}, which utilizes PyTorch as its underlying inference engine. Transfer learning was employed by initializing the detector with pretrained weights and subsequently fine-tuning the model using the custom traffic sign dataset.

The resulting detector was capable of recognizing all six traffic sign classes in real time while maintaining sufficient throughput for integration within the autonomous navigation loop.

\subsubsection{Traffic Sign Distance Estimation}

In addition to classification, traffic sign proximity information is required to determine when navigation actions should be executed.

Unlike AprilTags, which provide precise geometric pose estimation from known fiducial dimensions, object detectors provide only bounding box predictions. Consequently, an approximate distance estimation strategy was adopted.

Since all traffic signs used in the experiments were standardized to dimensions of approximately 8 cm × 8 cm, the largest side of the predicted bounding box was used as a proxy for proximity estimation. Larger bounding box dimensions indicate closer signs and therefore receive higher navigation priority. This approach enabled reliable sign prioritization while maintaining computational simplicity suitable for real-time deployment.

\subsection{Autonomous Driving Framework}

The proposed autonomous driving framework was designed to address the core tasks of the FIRA Urban Challenge, namely lane following, traffic sign interpretation, and obstacle avoidance. Unlike conventional modular approaches that treat these tasks independently, the proposed system integrates perception, decision making, and control within a unified architecture capable of operating entirely from RGB vision. The framework combines classical computer vision techniques for lane and obstacle detection with a deep learning based traffic sign recognition module. These perception components are coordinated through a hierarchical finite state machine (FSM) architecture and executed using a lightweight proportional-derivative (PD) controller, enabling reliable real-time operation on embedded hardware.

\begin{figure}[ht]
\centering
\includegraphics[width=1.0\columnwidth]{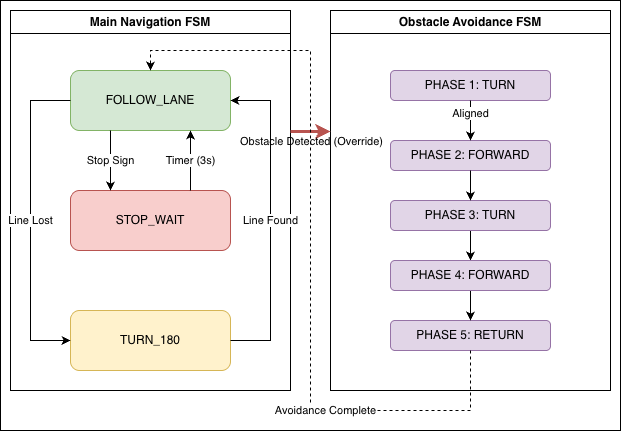}
\caption{Hierarchical dual finite state machine architecture.}
\label{fig:fsm}
\end{figure}

Fig.~\ref{fig:fsm} illustrates the overall autonomous driving architecture. The camera continuously provides image streams that are processed by both the classical vision pipeline and the YOLO-based traffic sign detector. The outputs of these perception modules are passed to the navigation FSM, which determines the appropriate driving behavior based on the current environmental context. Finally, steering and velocity commands are generated by the control layer and executed by the AGILEX LIMO platform.

\subsubsection{Hierarchical Finite State Machine Architecture}

The behavioral decision-making layer is implemented using a hierarchical dual FSM architecture. Finite state machines have long been used to structure behavioral decision making in autonomous urban driving systems, including those developed for the DARPA Urban Challenge \cite{urmson2008boss}. The primary FSM, referred to as the Navigation FSM, manages normal driving operations including line following, traffic sign execution, junction handling, and path recovery. A secondary FSM is dedicated exclusively to obstacle avoidance and operates with higher priority than all navigation-related states.

Under normal operating conditions, the Navigation FSM continuously evaluates lane position and traffic sign information to determine steering commands. When an obstacle enters a predefined danger region, control is immediately transferred to the Obstacle Avoidance FSM. This state transition temporarily suspends normal navigation and initiates an avoidance maneuver. Once the obstacle has been safely bypassed, control is returned to the Navigation FSM and the robot resumes autonomous driving. This hierarchical structure ensures that safety-critical behaviors always take precedence over route-following objectives.

\subsubsection{Lane Following Strategy}

Lane following serves as the primary navigation behavior throughout the autonomous driving task. The proposed approach utilizes color-based segmentation to isolate the green lane from the camera image. Since the competition environment contains varying illumination conditions and floor textures, images are first converted into HSV color space to improve robustness against lighting variations. A green color mask is subsequently applied to extract the navigable lane region.

To reduce computational complexity while maintaining responsiveness, a dynamic Region of Interest (ROI) is employed. Rather than processing the entire image, the algorithm focuses only on the region immediately relevant to lane tracking. The centroid of the detected lane segment is computed, and the lateral displacement between the centroid and the image center is used as the control error:

\begin{equation}
e = x_c - x_r
\end{equation}

where $x_c$ represents the horizontal coordinate of the lane centroid and $x_r$ denotes the image center.

A proportional-derivative controller generates steering commands according to

\begin{equation}
u(t) = K_p e(t) + K_d \frac{de(t)}{dt}
\end{equation}

where $K_p$ and $K_d$ are the proportional and derivative gains, respectively.

The proportional component drives the vehicle toward the lane center, while the derivative component suppresses oscillations and improves stability during cornering. Since the system exhibited negligible steady-state error during experimental testing, the integral term was omitted to reduce computational overhead and avoid controller windup.

\subsubsection{Junction Detection and Path Recovery}

One of the major challenges in the FIRA Urban Challenge is handling T-junctions and sharp turns that may not be accompanied by explicit traffic signs. Traditional lane-following methods often fail in these situations because the lane temporarily disappears from the robot's central field of view.

To address this limitation, a dynamic ROI mechanism was incorporated into the navigation framework. When the visible lane approaches termination, the robot reduces its velocity and performs a bilateral analysis of the image. The system evaluates the amount of visible lane information on both sides of the field of view and selects the direction containing the largest navigable region. The ROI is subsequently shifted toward the selected side, allowing the PD controller to execute a smooth turning maneuver.

If the lane becomes completely invisible, a path recovery routine is activated. The robot first performs a short scanning motion using left and right ROI shifts. If the lane remains undetected, a 180-degree rotation is executed to reacquire the navigation path. This recovery strategy improves robustness against temporary lane loss caused by complex intersections, localization errors, or abrupt lighting changes.

\subsubsection{Traffic Sign Driven Navigation}

Traffic sign recognition is integrated directly into the Navigation FSM through a fine-tuned YOLOv8n object detector. The detector recognizes six traffic sign classes commonly encountered in the FIRA Urban Challenge environment as shown in Section~\ref{sec:sign}

A dedicated sign-detection ROI is defined ahead of the vehicle to limit detections to signs that are immediately relevant to navigation decisions. The detector continuously monitors this region while the lane-following controller remains active.

Once a traffic sign is detected, the corresponding behavioral command is issued by the FSM. Directional signs trigger turning actions at upcoming intersections, while stop signs temporarily halt the vehicle before navigation resumes. No-entry and dead-end signs trigger a 180-degree rotation that redirects the robot toward a valid route. When multiple signs are visible simultaneously, priority rules are applied, with stop signs receiving the highest priority.

The YOLOv8n detector demonstrated robust performance under varying illumination conditions, partial occlusions, and non-frontal viewing angles. This capability is particularly important in mobile robotic applications where traffic signs may not always appear under ideal viewing conditions. Furthermore, the lightweight architecture maintained an average inference rate of approximately 15 FPS on CPU hardware, making it suitable for real-time deployment.

\subsubsection{Obstacle Avoidance Strategy}

Obstacle avoidance represents the highest-priority navigation behavior within the proposed framework. The competition environment contains orange traffic cones that must be detected and safely bypassed while maintaining awareness of the lane.

Obstacle detection is performed using a color-based segmentation approach. An HSV mask is applied to isolate orange-reddish regions corresponding to traffic cones. Morphological filtering is subsequently used to remove noise and improve detection consistency. Bounding boxes are generated around candidate obstacles and evaluated within a dedicated obstacle detection ROI.

To support risk-aware navigation, the obstacle detection ROI is divided into three operational regions: a safe zone, a warning zone, and a danger zone. Obstacles detected within the safe zone are monitored but do not trigger avoidance behavior, while objects entering the warning zone indicate a potential hazard. Only obstacles that reach the danger zone activate the obstacle avoidance FSM, ensuring that avoidance maneuvers are initiated only when necessary.

Only obstacles entering the danger zone trigger avoidance actions. This design prevents the robot from reacting to distant objects while still maintaining sufficient reaction time for collision avoidance.

A secondary lane-tracking ROI remains active during obstacle avoidance. This larger ROI allows the robot to maintain visibility of the lane throughout the avoidance maneuver and facilitates smooth reintegration into the navigation path once the obstacle has been bypassed.

\begin{figure}[ht]
\centering
\includegraphics[width=1.0\columnwidth]{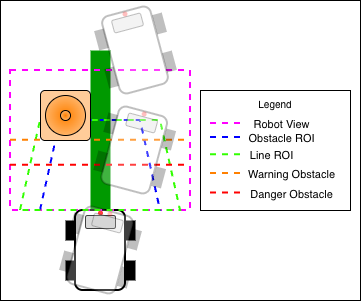}
\caption{Visual sequence of the obstacle avoidance procedure.}
\label{fig:avoidance}
\end{figure}

Fig.~\ref{fig:avoidance} presents a visual sequence of the obstacle avoidance process. When an obstacle enters the danger zone and activates the Obstacle Avoidance FSM as shown in Fig.~\ref{fig:danger_regions}. The robot immediately begins steering away from the obstacle while maintaining visual tracking of the lane. Fig.~\ref{fig:avoidance} shows the vehicle progressing alongside the obstacle while preserving a safe clearance distance. Once the obstacle has been sufficiently bypassed, the robot initiates a return maneuver toward the navigation path. Finally, the robot will successfully reacquire its lane and resume its normal line-following behavior under the Navigation FSM. This multi-stage procedure enables smooth obstacle avoidance while minimizing deviations from the intended trajectory.

Internally, the avoidance process is implemented as a five-stage FSM consisting of obstacle detection, avoidance steering, obstacle bypass, lane return, and lane recentering. Each stage uses a PD controller to minimize alignment errors between the obstacle boundary and the lane edge. This approach generates smooth trajectories and avoids abrupt steering actions that could destabilize the robot.

\begin{figure}[ht]
\centering
\includegraphics[width=1.0\columnwidth]{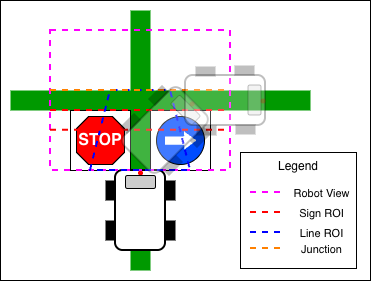}
\caption{Line following and sign recognition ROI's diagram}
\label{fig:signs}
\end{figure}

\begin{figure}[ht]
\centering
\includegraphics[width=1.0\columnwidth]{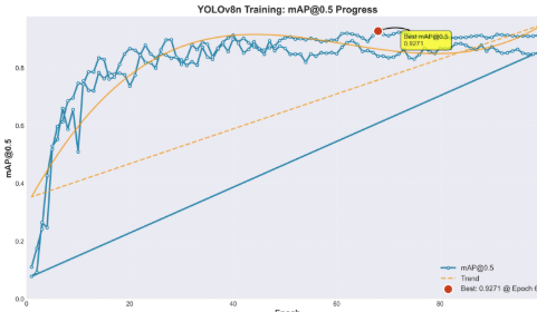}
\caption{mAP@.5 Graph made with results provided by Ultralytics training process.}
\label{fig:YOLOv8n Training}
\end{figure}

\section{Experimental Results} \label{sec:experiments}

Experiments were conducted using the AGILEX LIMO platform~\cite{agilex_limo} under FIRA-style environments. The onboard computer was equipped with an Intel Core i5 processor and 8 GB of RAM running Ubuntu 22.04 and ROS2 Humble. Experimental trials demonstrated that the robot was capable of performing all primary tasks required by the FIRA Urban Challenge, including line following, traffic sign interpretation, junction navigation, and obstacle avoidance, while maintaining real-time operation using onboard CPU computation.
Although stereo vision was available, only a single camera stream was utilized throughout this work to reduce computational overhead and evaluate the feasibility of RGB vision-based autonomous driving. The perception pipeline employed a YOLOv8n detector trained to recognize six traffic sign classes commonly encountered in the FIRA Urban Challenge, while obstacle avoidance was performed through the detection of orange traffic cones. Vehicle motion was controlled using a PD-based steering controller integrated within a hierarchical finite state machine architecture. Experimental evaluation demonstrated an average processing speed of approximately 14.5 FPS using only onboard CPU resources, enabling reliable real-time line following, traffic sign recognition, junction handling, and obstacle avoidance.

\subsection{Real-Time Embedded Deployment}

The complete framework was deployed on the AGILEX LIMO robot using only onboard CPU resources and an RGB-D camera (use RGB stream only). The perception pipeline, YOLO detector, finite state machine logic, and PD controller executed concurrently while maintaining real-time performance. Experimental evaluation demonstrated an average processing rate at 14.5 FPS, which proved sufficient for autonomous driving tasks in FIRA-style environments. The resulting system successfully integrated lane following, traffic sign interpretation, obstacle avoidance, and path recovery into a unified end-to-end autonomous driving framework suitable for embedded robotic applications.

\subsection{AprilTag versus YOLO Evaluation}

A comparative study was conducted between AprilTag-based and YOLO-based traffic sign recognition systems. The AprilTag implementation utilized the OpenCV ArUco detector \cite{garrido2014aruco} configured for the 36h11 marker family \cite{apriltag2011}. Six unique marker identifiers were assigned to correspond to the navigation commands used throughout the experiments.

The YOLO-based solution employed the fine-tuned YOLOv8n detector described in Section VI. A comparative study was conducted between AprilTag and YOLO based perception systems.

\begin{table}[ht]
\centering
\caption{Comparison Between AprilTag and YOLO}
\begin{tabular}{lcc}
\toprule
Metric & AprilTag & YOLOv8n \\
\midrule
Detection Accuracy & High & High \\
Robustness to Occlusion & Low & High \\
Lighting Robustness & Medium & High \\
Distance Estimation & Excellent & Good \\
CPU Throughput & 30 FPS & 13--16 FPS \\
Generalization & Low & High \\
\bottomrule
\end{tabular}
\label{tab:comparison}
\end{table}

\begin{figure}[ht]
\centering
\includegraphics[width=1.0\columnwidth]{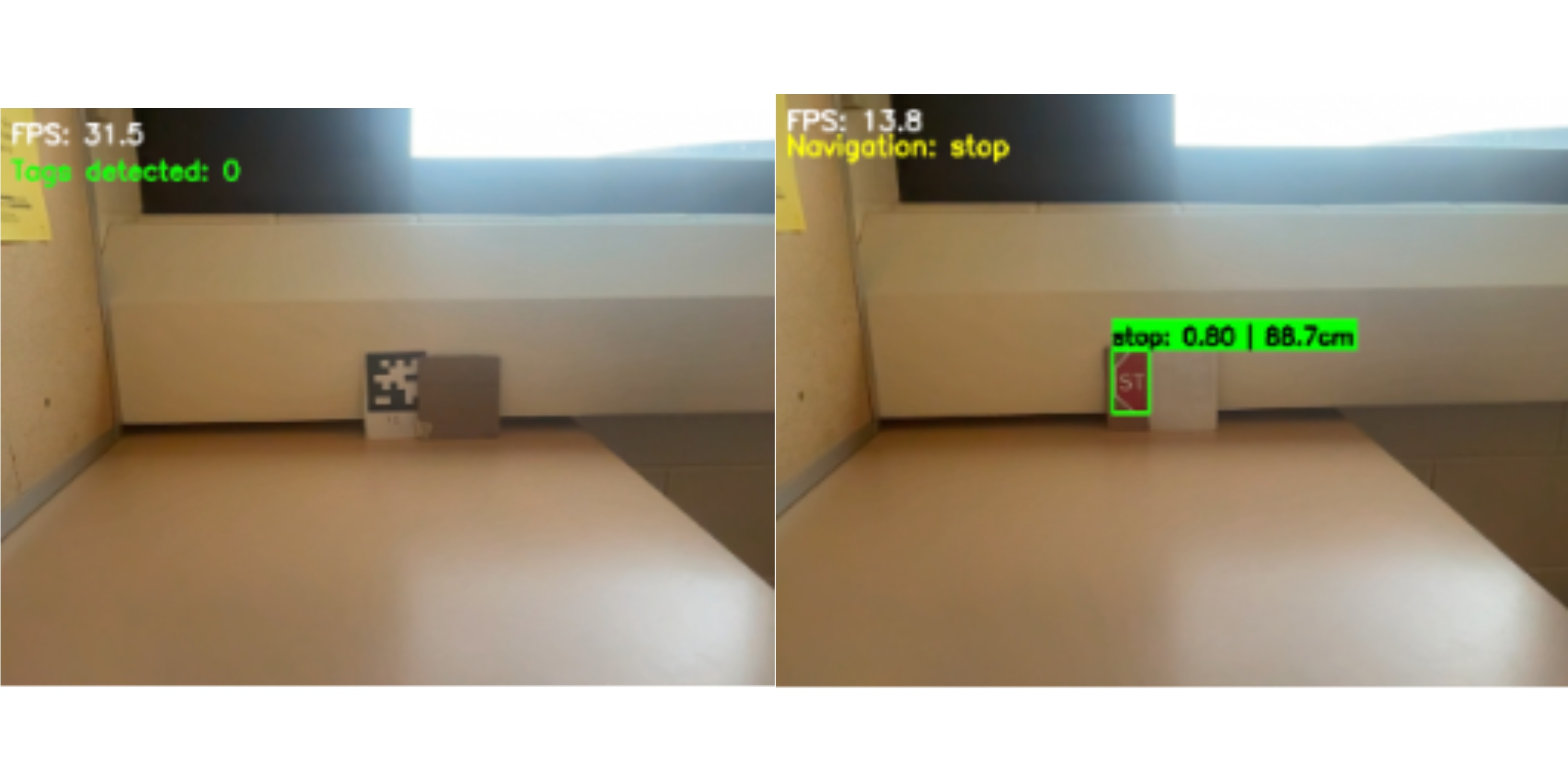}
\caption{AprilTag vs YOLO under partial occlusion}
\label{fig:occlusion}
\end{figure}

While AprilTags achieve superior accuracy and distance estimation, YOLO demonstrates stronger robustness under realistic operating conditions as shown inFig.~\ref{fig:occlusion}.

\subsection{Accuracy and Robustness}

AprilTags demonstrated extremely high identification accuracy whenever the complete marker was visible within the image. However, the detector's performance degraded rapidly under partial occlusion or significant viewpoint distortion.

In contrast, the YOLO-based detector demonstrated greater robustness under challenging operating conditions. Fig.~\ref{fig:occlusion} illustrates representative examples. While the AprilTag detector failed when a portion of the marker was obscured, the YOLO detector successfully identified partially visible traffic signs with high confidence.

This robustness is particularly important in mobile robotics applications where traffic signs are frequently viewed from non-frontal angles and may be partially occluded by environmental objects.

\subsection{Detection Performance}

\begin{figure}[ht]
\centering
\includegraphics[width=1.0\columnwidth, trim=2cm 1cm 2cm 0cm,
    clip]{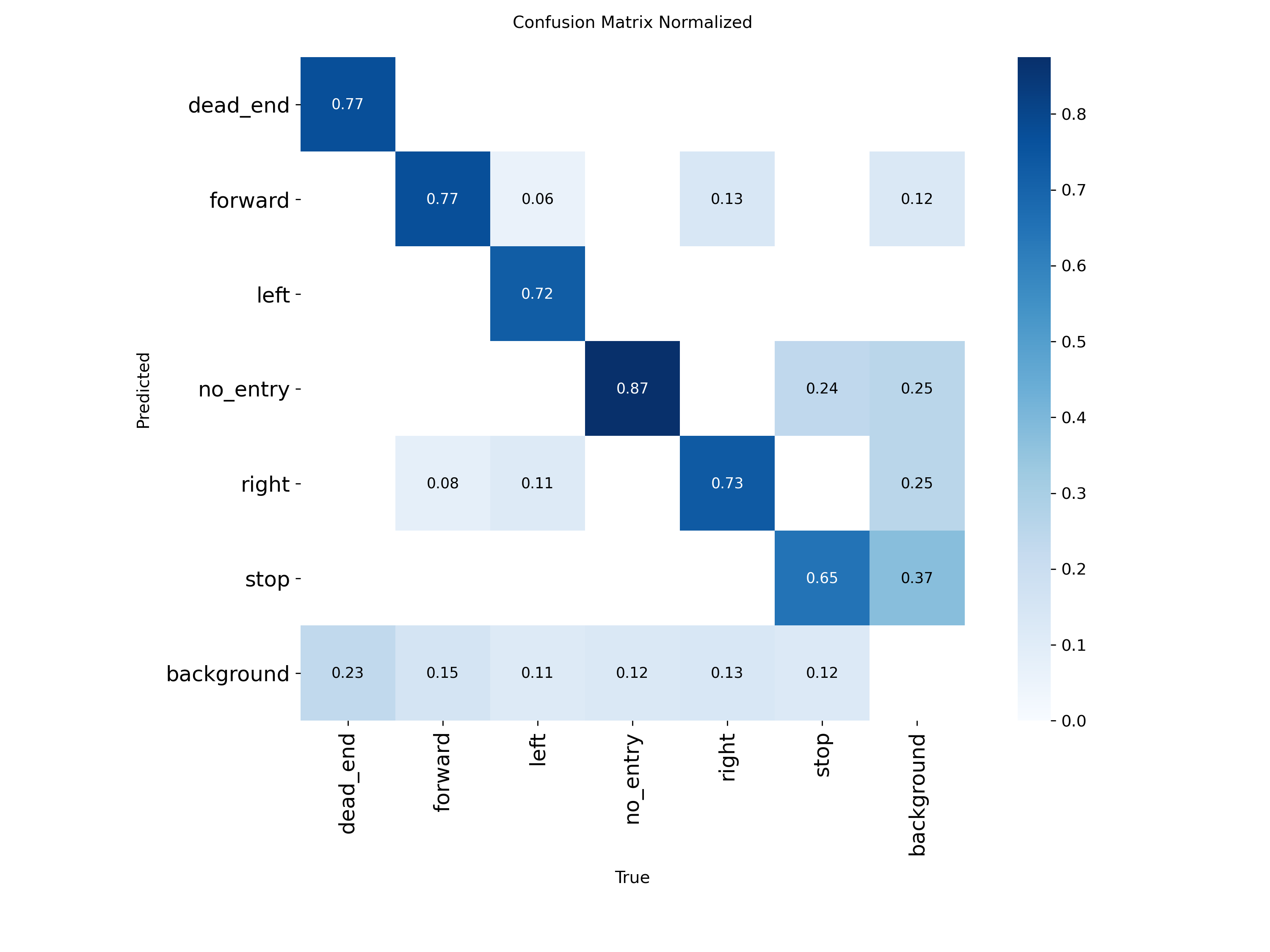}
\caption{Confusion matrix of the fine-tuned YOLOv8n traffic sign detector.}
\label{fig:confusion_matrix}
\end{figure}

The YOLOv8n training process achieved strong convergence and maintained stable validation performance throughout training. Fig.~\ref{fig:YOLOv8n Training} presents the evolution of the mAP@0.5 metric during training, while Fig.~\ref{fig:confusion_matrix} illustrates the resulting confusion matrix.

The confusion matrix reveals that most classes were recognized reliably. The primary source of classification error occurred between the Stop and No Entry classes due to their similar red color patterns and shared visual features. Despite these occasional confusions, overall detection performance was sufficient for reliable autonomous navigation.

\subsection{Latency and Throughput}

Real-time performance is essential for autonomous driving applications. The AprilTag implementation achieved approximately 30 FPS on CPU hardware. The YOLOv8n detector achieved between 13 and 16 FPS, corresponding to approximately half the throughput of the fiducial-based approach.

\begin{figure}[ht]
\centering
\includegraphics[width=1.0\columnwidth]{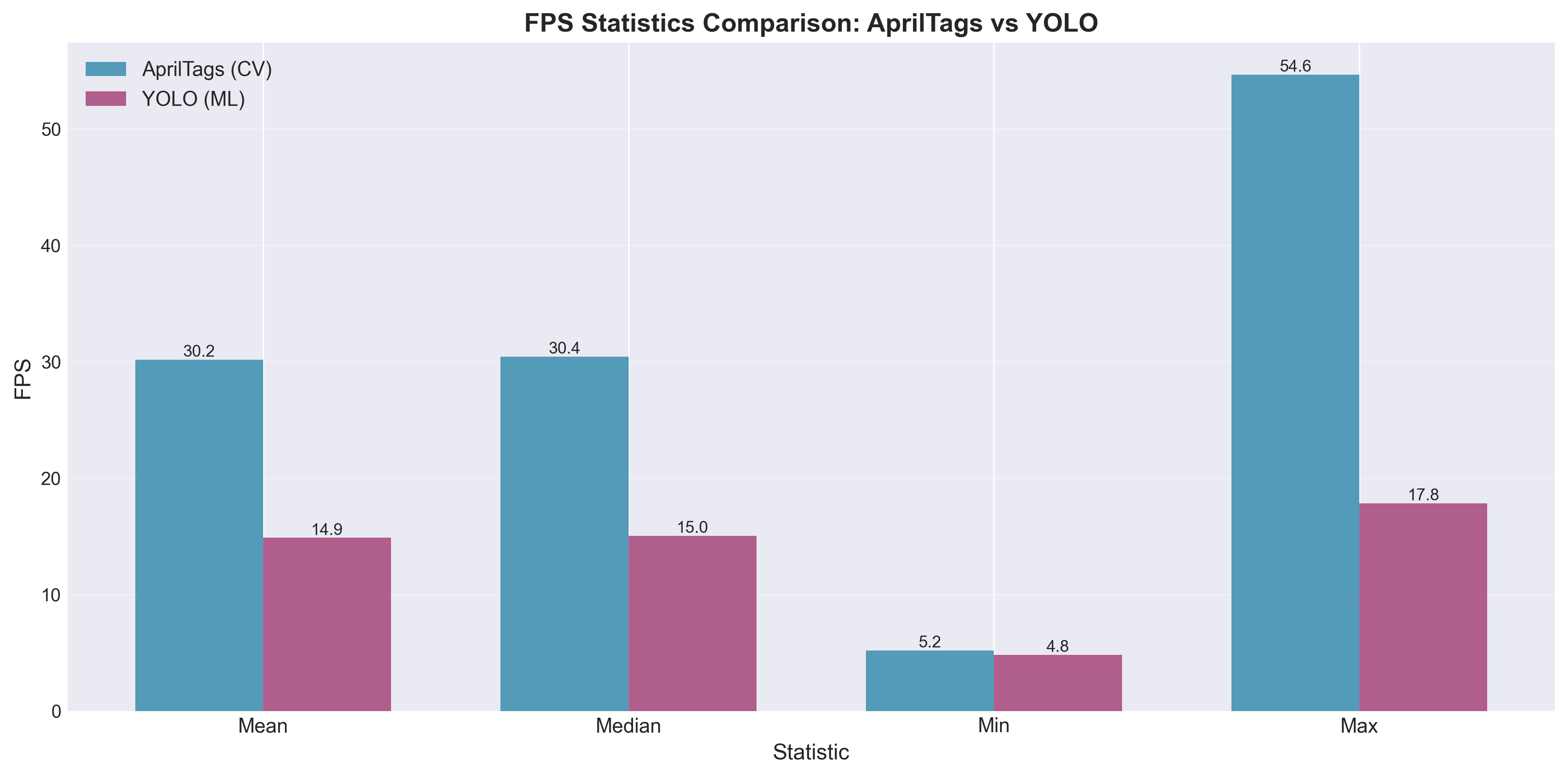}
\caption{Processing throughput comparison between AprilTag and YOLO-based detection methods.}
\label{fig:throughput}
\end{figure}

Although slower, the YOLO detector remained well within the requirements of the autonomous driving framework and provided significantly improved robustness under realistic operating conditions. Fig.~\ref{fig:throughput} summarizes the observed throughput measurements.

\subsection{Discussion}

The results demonstrate that a hybrid perception strategy effectively balances robustness and computational efficiency. Classical image processing provides reliable lane and obstacle detection while YOLO contributes robust traffic sign recognition under challenging environmental conditions. The comparison study further indicates that YOLO is better suited for real-world FIRA environments despite its lower throughput compared to AprilTags.

The experimental results indicate a clear trade-off between geometric precision and environmental robustness. AprilTags provide superior identification consistency and more accurate distance estimation because the detector relies on known geometric marker dimensions. However, their effectiveness depends heavily on maintaining full visibility of the fiducial marker.

Conversely, the YOLOv8n detector demonstrated greater tolerance to partial occlusions, perspective distortions, and illumination changes. Given the dynamic and unpredictable nature of FIRA competition environments, the YOLO-based approach was ultimately selected for integration into the final autonomous driving system.

\section{Conclusion}

This paper presented a hybrid vision-based autonomous driving framework for the FIRA Urban Challenge. By combining classical image processing, YOLO based traffic sign recognition, finite state machine decision making, and PD control, the system achieves reliable, real-time autonomous navigation using only an RGB-D camera and embedded CPU resources. Experimental evaluation demonstrated that the proposed framework successfully integrated lane following, traffic sign recognition, junction handling, and obstacle avoidance within a unified architecture capable of real-time operation on embedded CPU hardware.

Future work will focus on extending the perception and navigation capabilities of the proposed framework. Potential directions include the incorporation of YOLO-based generalized obstacle detection, lightweight semantic segmentation, monocular depth estimation, and higher-level path planning algorithms. As object detection architectures continue to evolve, future implementations will investigate the use of newer models such as YOLO26~\cite{yolo26} to improve detection robustness and inference speed on resource-constrained robotic platforms. These improvements may enable more complex scene understanding while preserving real-time performance. Additionally, Vision Language Action (VLA) models \cite{kim2024openvla} will be explored to support higher-level reasoning and decision-making for autonomous navigation.

\bibliographystyle{IEEEtran}
\bibliography{references}

\end{document}